%% file: main.tex
\documentclass[runningheads]{llncs}
\usepackage[T1]{fontenc}
\usepackage[utf8]{inputenc}
\usepackage{graphicx}
\usepackage{booktabs}
\usepackage{array}
\usepackage{amsmath}
\usepackage{xcolor}
\usepackage{microtype}
\usepackage{placeins}
\usepackage{xurl}
\usepackage[hidelinks]{hyperref}
\hypersetup{pdftitle={Transferring tuned configurations of continuous metaheuristics to subset selection: a parameter-swap study on maximum coverage},
  pdfauthor={Piotr Urba\'nczyk, Aleksandra Urba\'nczyk}}
\newcommand{\CS}{\ensuremath{\mathrm{C}{\leftarrow}\mathrm{S}}}
\newcommand{\SC}{\ensuremath{\mathrm{S}{\leftarrow}\mathrm{C}}}

\makeatletter
\@ifundefined{credits}{\newenvironment{credits}{\par\small}{\par}}{}
\@ifundefined{discintname}{\newcommand{\discintname}{Disclosure of Interests}}{}
\makeatother

\begin{document}

\title{Transferring tuned configurations of continuous metaheuristics to subset selection: a parameter-swap study on maximum coverage}
\titlerunning{Transferring tuned configurations to subset selection}



\author{Piotr Urba\'nczyk\inst{1,2}\orcidID{0000-0001-8838-2354} \and Aleksandra Urba\'nczyk\inst{3}\orcidID{0000-0002-6040-554X}}
\authorrunning{P. Urba\'nczyk and A. Urba\'nczyk}
\institute{Sano
 -- 
 Centre for Computational Personalised Medicine, Czarnowiejska 36, 30-054 Krak\'ow, Poland\\
\email{p.urbanczyk@sanoscience.org}
\and
Jagiellonian University, Go{\l}\k{e}bia 24, 31-007 Krak\'ow, Poland
 \and
AGH University of Krakow, al.~Mickiewicza 30, 30-059 Krak\'ow, Poland\\
\email{aurbanczyk@agh.edu.pl}}

\maketitle

\begin{abstract}
Continuous metaheuristics can solve subset-selection problems by decoding a real-valued vector into a subset, but
their parameters are often tuned on continuous benchmark functions. How well such configurations transfer, and which
parameters matter, is an open question. For 25 algorithms, we compare configurations tuned with irace on p-median and
p-centre problems (S) and on continuous benchmark functions (C). Both are evaluated
on ten unseen maximum-coverage instances with known optimal values. Paired Wilcoxon tests with Holm correction favour S
in 72 of the 250 algorithm--instance pairs and C in 21, with no significant difference detected in the remaining 157.
For the algorithms with the strongest effects,
the best and second-best configurations from the same tuning run differ much less than S and C do.
Swapping groups of parameters between S and C in both directions shows that the inertia weight and
acceleration coefficients account for the gain of three role-based particle swarm optimisation
 hybrids on the smallest networks. This gain appears even at a problem size also used in continuous tuning. The
population-size parameter accounts for most of the gain of three differential evolution
 algorithms on a larger network, and the role probabilities account for another role-based hybrid's preference for C.
Although the gains cannot be attributed to the problem class alone, as the tuning protocols differ in more than the class,
the results suggest where to look first when a continuous configuration is reused on subset problems.
\end{abstract}

\section{Introduction}\label{sec:intro}

Continuous metaheuristics such as particle swarm optimisation (PSO) and differential evolution (DE) can be applied to
combinatorial problems by searching a real-valued vector and decoding it into a solution, as random keys do for
sequencing problems~\cite{bean1994}. To select a subset of $k$ items, the decoder takes the $k$ largest coordinates of a
vector in $[0,1]^n$. The search operators are unchanged, and so are their parameters, which are often tuned once on
continuous benchmark functions and then reused. Automatic configuration tools such as irace~\cite{lopezibanez2016} can
retune them on the problem class of interest, but retuning is costly, and a tuned configuration is not guaranteed to
perform well beyond the problem instances it was tuned on~\cite{smit2010}. Decoded subset problems differ from continuous benchmarks
both in the search landscape and, often, in dimension. How much of a configuration tuned on continuous benchmarks
remains useful on such a problem, and which of its parameters matter, is an open empirical question.

In this paper, we compare two configurations of 25 algorithms, one tuned on subset problems and one on
continuous benchmarks, on ten maximum-coverage instances whose optimal values are known and which neither tuning used.
We examine whether the two configurations perform differently on these instances, whether the differences exceed those
between alternative configurations returned by the same tuning run, and which groups of parameters account for them.
To identify these groups, we swap one group of parameters at a time between the two configurations, and find that
single groups account for the gains of three role-based PSO hybrids and three DE algorithms and the preference of one PSO hybrid for the
continuous configuration.

Section~\ref{sec:related} reviews related work, Section~\ref{sec:design} describes the methodology,
Section~\ref{sec:results} presents and discusses the results, and Section~\ref{sec:conclusion} concludes the paper.

\section{Related work}\label{sec:related}

That a configuration tuned on one set of problems need not suit another has been studied as the trade-off between
generalist and specialist tuning~\cite{smit2010}. A related line of work considers instance size.
Mascia et al.~\cite{mascia2013} tune on small instances and derive scaling laws for the parameter values to be used on
large ones. For DE, Piotrowski~\cite{piotrowski2017} shows that the best population size depends on the algorithm, the budget
and the problem. These studies stay within one problem class, whereas we compare configurations tuned on two classes
and evaluate both on a third problem that neither tuning used. To find which parameters matter, we swap groups of
them between the two configurations, a one-step form of ablation analysis~\cite{fawcett2016}.

\section{Methodology}\label{sec:design}

\subsection{Algorithms}

The 25 algorithms form an existing benchmark set of our metaheuristic library, chosen for its computational cost and
fixed before any experiment. The set contains the inertia-weight PSO~\cite{kennedy1995,shi1998modified}, SPSO2011~\cite{zambrano2013}, the
role-based PSO variants and hybrids of~\cite{urbanczyk2026anarchy,urbanczyk2026roles}, the DE algorithms
(JADE~\cite{zhang2009}, SHADE~\cite{tanabe2013}, L-SHADE~\cite{tanabe2014}, jSO~\cite{brest2017} and
L-SRTDE~\cite{stanovov2024}), the IKUN density-guidance mechanism~\cite{lian2026} added to DE, a genetic algorithm and PSO
(IKUN-DE, IKUN-GA and IKUN-PSO), and AGOA~\cite{li2026}.

In the role-based algorithms, roles modify the velocity update of the particles. Six informed roles move a particle
away from its own or the swarm's best position (rejector and rebel), towards the corresponding worst position
(defeatist and contrarian) or away from it (escapist and eschewer), and two uninformed roles randomise the movement
without using these positions (amnesiac and anarchic). RR-PSO, EE-PSO and
CD-PSO use the rebel--rejector, eschewer--escapist and contrarian--defeatist role pairs. AddPSO, FDPSO and PDPSO are
the additive, full-disjoint and partial-disjoint hybrids of the informed roles~\cite{urbanczyk2026roles}. The suffix
-R adds the two uninformed roles, and -R-Var keeps only these two. AddPSO-W and DPSO-W (D for disjoint) instead combine
the standard update with a third uninformed role, the wanderer.

\subsection{Tuned configurations}

\enlargethispage{1.5\baselineskip}

\textls[-10]{Each algorithm was tuned twice with irace~4.5 (Table~\ref{tab:configs}). The subset-tuned configuration (S) was obtained
on 14 instances, namely seven OR-Library graphs~\cite{beasley1990}, each solved as a p-median and as a p-centre problem.
The continuous-tuned configuration (C) was obtained on 36 continuous benchmark instances. Both tuning runs tuned the same
parameters. A tuning run ends with a few final configurations, which irace calls elite configurations, and S and C are
the best of each tuning run.}

Clipping at the bounds can create ties at 0 or 1, and a tie that crosses the selection threshold is broken by index. Subset tuning therefore used reflection at the bounds, and C keeps its tuned values but is
evaluated with reflection in the same 16 algorithms. The other nine (the DE algorithms, IKUN-DE, IKUN-GA, AGOA and
SPSO2011) keep their own boundary handling in both configurations.

\begin{table}[t]
\caption{The two tuning protocols. $k$: number of tuned parameters; $D$: dimension of a continuous instance.}\label{tab:configs}
\centering
\input{tables/tab_configs.tex}
\end{table}

\subsection{Test instances}

The test instances are built on the GR~\cite{galvao1996}, S\~ao Jos\'e dos Campos (SJC, the smallest and the largest of five) and TSPLIB
PCB3038~\cite{reinelt1991} networks, as collected by Wang and Zhou~\cite{wang2026} (Table~\ref{tab:instances}). In each
instance, $p$ of the $n$ nodes are chosen as sites so as to maximise the number of nodes within distance $r$ of a chosen
site, with the $(p,r)$ combinations published for these networks. An instance is named by its network and size, radius
and number of sites, so that SJC818 S800 p5 has $n=818$, $r=800$ and $p=5$. Coverage instances built on the graphs
used for tuning were excluded, so no test instance shares a network with a tuning instance.

The optimal value of every instance was computed by integer programming or exhaustive enumeration. The instances were
selected on these values alone, before any metaheuristic was run: for the two smallest published radii of each network,
the $p$ whose optimal coverage is closest to 75\,\%, so that the optimum leaves part of the network uncovered, and for
PCB3038, which has one published radius, also the largest $p$ with a proven optimum.

\begin{table}[t]
\caption{Test instances. Coverage: percentage of nodes covered by the optimum. Evaluations: run budget
$\min(\max(100p(n-p),5\cdot 10^3),10^6)$. Solved by baselines: iterated and restarted local search both find the optimum
in all 30 runs.}\label{tab:instances}
\centering
\input{tables/tab_instances.tex}
\end{table}

\subsection{Experimental protocol and statistical analysis}

To compare the two configurations, each was run 30 times on every instance with the same 30 predefined seeds, so that
runs of S and C can be paired by seed. Each run received the evaluation budget given in Table~\ref{tab:instances}, five
times that of a run in subset tuning (Table~\ref{tab:configs}). Four baselines were run in the same way,
namely greedy selection, iterated local search, restarted local search with single-site exchanges and random search.
In total, the main comparison comprises 16,200 runs.

For each algorithm and instance, the final objective values of S and C were compared with the two-sided Wilcoxon signed-rank
test~\cite{wilcoxon1945}, paired by seed, with the ranks of zero differences split evenly between the positive and negative
rank sums. The
$p$-values were adjusted with Holm's procedure~\cite{holm1979} over all 250 algorithm--instance pairs. As effect size we
use the Vargha--Delaney statistic $A_{12}$~\cite{vargha2000}, the probability that a run of S yields a better value than
a run of C, with ties counted as one half, over all $30\times30$ pairs of runs. Values above 0.5 favour S, and values of
at least 0.71 or at most 0.29 are large effects~\cite{vargha2000}. A pair is labelled ``S better'' or ``C better'' if its adjusted $p$-value is below
0.05, and ``no difference'' otherwise. A non-significant result does not show that the configurations are equivalent, since
smaller differences can go undetected (Section~\ref{sec:rq1}).

\subsection{Experiments on the largest differences}\label{sec:followup-method}

Three follow-up experiments examine the largest differences of the main comparison: whether they exceed those between
two final configurations of one tuning run, and which parameter groups account for them. They were designed from its
results, with decision rules fixed before the runs, and reuse its instances and seeds, so they do not confirm it
independently.

The \emph{within-run check} concerns the seven algorithms with a significant difference in the same direction on all four GR
instances ($n=100$--$150$). For each, we also ran the second-best final configuration of each tuning run. The difference
between S and C is said to ``hold'' if, on at least three of four instances, the $|A_{12}-0.5|$ between the best and
second-best configurations of one tuning run is smaller than between S and C and, where both second-best configurations
exist, they differ in the same direction as S and C. Holm correction was applied separately over the 48 within-run and the 20 second-best comparisons.

The \emph{parameter-group swap} divided the tuned parameters of the same seven algorithms into three groups: the PSO base
parameters (inertia weight $w$ and acceleration coefficients $c_1$ and $c_2$), the role coefficients, which scale the
role-specific terms of the velocity update, and the role probabilities or fractions, which set how often each role is
applied. For IKUN-GA, the groups are its variation, niching and elitism parameters. Each group was swapped as a whole in
both directions: \SC{} denotes S with one group taken from C, and \CS{} denotes C with one group taken from S. The
\emph{population swap} exchanged only the population-size parameter of SHADE, L-SHADE, L-SRTDE and jSO on the two SJC818
instances ($n=818$), the smallest instances on which the first three gain under S.

Each variant was compared with the configuration it was built from. With $E=A_{12}(\mathrm{S},\mathrm{C})-0.5$, the
\emph{shift} of a variant toward the other configuration is $A_{12}(\mathrm{S},\SC)-0.5$ or
$A_{12}(\CS,\mathrm{C})-0.5$, and its \emph{share} is the shift divided by $E$. A share close to 1 means that swapping the group
moves the configuration about as far as the whole difference between S and C. It does not mean that the variant
performs exactly like the other configuration. Shares of different groups need not add up to one.

A group is said to ``carry the difference'' if, in both directions, the shift is significant with a positive share on at
least three of four instances (both instances in the population swap) and the median share is at least 0.5. It
``contributes'' if it does not carry the difference but meets the significance condition in one direction on at least two
of four instances (one of two in the population swap), and otherwise it makes ``no detectable contribution''. Holm correction was
applied within each swap experiment (168 and 16 comparisons). jSO, for which S and C did not differ on SJC818, is
labelled ``no effect in the main comparison''. All 6,960 runs of these experiments completed, each with the seed of
the corresponding main-comparison run.

\section{Results and discussion}\label{sec:results}

\subsection{Differences on the test instances}\label{sec:rq1}

\begin{figure}[t]
\centering
\includegraphics{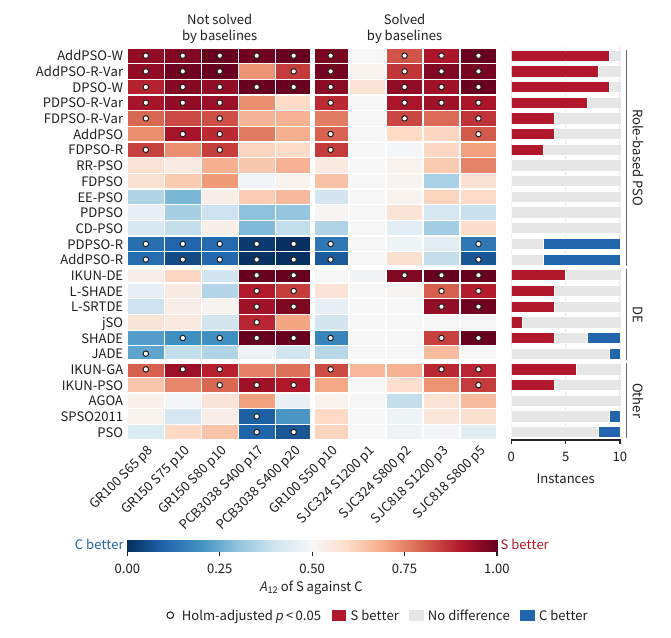}
\caption{Main comparison: $A_{12}$ of S against C per algorithm and instance (30 runs each). Red favours S, blue
favours C, and circles mark Holm-adjusted $p<0.05$. Algorithms are grouped by family, and instances by whether both
local-search baselines always solve them. Bars give the number of instances per label.}\label{fig:verdicts}
\end{figure}

Fig.~\ref{fig:verdicts} shows $A_{12}$ for all 250 algorithm--instance pairs. S is significantly better in 72 pairs and
C in 21, and no difference is detected in 157. Of the 25 algorithms, 19 differ significantly on at least one instance,
while RR-PSO, EE-PSO, CD-PSO, FDPSO, PDPSO and AGOA do not differ on any.

All 93 significant differences are large ($|A_{12}-0.5|\ge0.264$). This reflects the strictness of the test more than
the data. With 30 paired runs and Holm correction over 250 pairs, the last significant pair required a raw $p$-value
below about $3\cdot10^{-4}$, whereas the smallest raw $p$-value of any pair with a medium effect is $1.2\cdot10^{-3}$.
The 157 non-significant pairs therefore do not rule out smaller differences, and 73 of them show small or medium effects.

The 14 role-based algorithms make up 44 of the pairs in which S is better and 14 of those in which C is better,
and the other 11 algorithms 28 and 7. The differences are not limited to hard instances. On the five instances
that both local-search baselines always solve, S is better in 34 pairs and C in 5, compared with 38 and 16 on the other five.

The largest gains are found in two kinds of role hybrid. AddPSO-W and DPSO-W favour S on 9 of 10 instances, and
AddPSO-R-Var, PDPSO-R-Var and FDPSO-R-Var on 8, 7 and 4 instances, respectively. Under S, AddPSO-W and DPSO-W move from
near the bottom to the middle of the ranking of the 25 algorithms by median final value (mean ranks over the ten
instances 13.55 and 12.10, against 21.70 and 20.15 under C). The leading algorithms JADE, jSO and AGOA
change little (4.60, 5.70 and 6.40 under C, 5.90, 6.70 and 6.55 under S). 

In two algorithms the preference is reversed. AddPSO-R and PDPSO-R favour C on 7 of 10 instances each and never
favour S, and together they make up 14 of the 21 pairs in which C is better.

\subsection{Differences within one tuning run}\label{sec:rq2}

The difference between S and C holds for all seven selected algorithms. The median $|A_{12}-0.5|$ is 0.083 between the
best and second-best configurations of the subset tuning runs and 0.055 between those of the continuous runs, compared
with 0.430 between S and C. On each of the 28 algorithm--instance pairs, the difference between S and C
exceeds every within-run difference by at least 0.153. When
both configurations are replaced by the second-best configurations of their tuning runs, S remains better on all 20
pairs where both exist. These belong to the five algorithms that favour S, because the continuous tuning runs of
AddPSO-R and PDPSO-R returned a single final configuration. Three of the 48 within-run comparisons are
significant, all on GR150, so two final configurations of one tuning run are not always interchangeable, but they
differ less than S and C.

\subsection{Parameter groups that account for the differences}\label{sec:rq3}

A post hoc grouping by instance size describes how the PSO gains vary with $n$. AddPSO-W, DPSO-W and the three -R-Var hybrids favour S in 18 of 20 pairs on the GR networks
($n=100$--$150$), in 5 of 10 at $n=324$ and in 14 of 20 at $n\ge818$. On the two instances with $n=100$, a dimension also
used in continuous tuning ($D=20$ and 100), they gain in 9 of 10 pairs, as often as at $n=150$. At this size, C is not
used beyond its tuned dimensions. Effects of dimension at larger $n$ and of the tuning protocol are not
excluded.

\begin{figure}[t]
\centering
\includegraphics{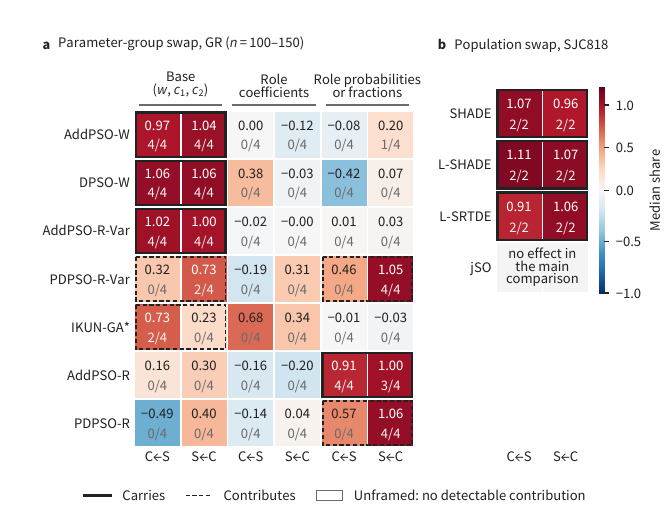}
\caption{Swap experiments: (a) parameter-group swap on the GR instances, (b) population swap on SJC818. *For IKUN-GA,
the three column groups of (a) hold its variation, niching and elitism parameters. Each cell gives
the median share of the difference between S and C reproduced by the swap and, below it, the number of instances that
move significantly toward the other configuration. Solid frames mark groups that carry the difference, dashed frames
groups that contribute.}\label{fig:followups}
\end{figure}

\textls[-10]{For AddPSO-W, DPSO-W and AddPSO-R-Var, the PSO base parameters carry the gain (Fig.~\ref{fig:followups}a and
Table~\ref{tab:m1a}). The shift is significant on all four instances in both directions, with median shares between
0.97 and 1.06, and the two role groups make no detectable contribution. Under S, the inertia weights of the three algorithms are
0.437, 0.652 and 0.652, compared with 0.074, 0.242 and 0.106 under C. Of all 168 comparisons, 44 move significantly
toward the other configuration and none away from it. Of the 21 algorithm--group combinations, 13 make no
detectable contribution, including the role coefficients in all seven algorithms.}

\textls[-10]{In PDPSO-R-Var and IKUN-GA, some groups contribute but none carries the difference. The median shares of PDPSO-R-Var sum
to 2.10 for \SC{} and 0.59 for \CS{}, and swapping one group at a time does not explain the difference of either
algorithm. Although subset tuning raises the inertia weight in 16 of 17 PSO-based algorithms, the median $A_{12}$ across
algorithms is not correlated with the change in inertia weight, the mean normalised distance between the configurations
or the number of tuned parameters (Spearman $\rho$ of 0.02, 0.03 and 0.11). PSO, for example, gains nothing under S, while its inertia weight rises from 0.33 to 0.89.}

\begin{table}[t]
\caption{Parameter-group swap: groups that carry or contribute to the difference (all others make no detectable contribution).
Favoured: configuration favoured in the main comparison on GR. Last two columns: instances moving significantly toward
the other configuration, and median share.}\label{tab:m1a}
\centering
\input{tables/tab_m1a.tex}
\end{table}

The DE family shows a different pattern over $n$. S is better in none of the 24 DE pairs with $n\le150$, where C is
better in 4, in 1 of 12 at $n=324$ and in 17 of 24 at $n\ge818$. Every tuned population-size parameter of the DE
algorithms is smaller in S (Table~\ref{tab:m3}), and the population grows with $n$ by construction. On SJC818, the population-size
parameter carries the gain of SHADE, L-SHADE and L-SRTDE. All 12 of their comparisons move significantly toward the
other configuration and none away from it, with shares between 0.83 and 1.24. On SJC818 S800 p5, for example, L-SRTDE
finds the optimum in 30 of 30 runs under S and in none with the population size of C, whereas C finds it in 1 of 30
runs, or in 26 of 30 with the population size of S. The population size accounts for most of the gain of the three
algorithms. Other DE parameters were not swapped individually and may play a smaller part. Population
size is not the only source of gains at large $n$, however. JADE and IKUN-DE run with a fixed population in both
configurations, yet IKUN-DE favours S on all four instances with $n\ge818$ ($A_{12}=1.00$) and on
SJC324 S800 p2.

\begin{table}[t]
\caption{Population swap on SJC818 ($n=818$): population-size factor and initial population $N_0$ under S and C,
$A_{12}$ in the main comparison and outcome of the swap (instances moving significantly toward the other
configuration, median share).}\label{tab:m3}
\centering
\input{tables/tab_m3.tex}
\end{table}

Finally, the preference of AddPSO-R for C is carried by its role probabilities. Under S, its escapist, eschewer and
contrarian probabilities are 0.846, 0.714 and 0.530, compared with 0.193, 0.047 and 0.024 under C. The
shift is significant on 4 of 4 instances for \CS{} (median share 0.91) and on 3 of 4 for \SC{} (median share 1.00),
while the base parameters and role coefficients make no detectable contribution. Because this group also contains the
probabilities of the standard and uninformed roles, the result does not show that the informed roles alone are
responsible. In PDPSO-R, the role fractions contribute (4 of 4 instances for \SC{}, none for \CS{}), but with share sums
of 1.49 and $-0.05$, swapping one group at a time does not explain its preference for C.

\subsection{Discussion}\label{sec:discussion}

Which of the two configurations is used matters for most of the algorithm set. The S configuration was favoured in
more than three times as many algorithm--instance pairs as C, and the losses are concentrated in two role-based PSO hybrids.
The largest gains concern algorithms that perform poorly with their continuous configuration and that subset tuning
moves to the middle of the ranking, while the leading algorithms are hardly affected. For the seven algorithms
checked, the differences are also far larger
than those between alternative configurations of one tuning run, so they do not depend on which of the available final
configurations is used.

In seven of the ten algorithms of the swap experiments that differ in the main comparison, a single parameter group carries the
difference. For the three role-based PSO hybrids it is the inertia weight and acceleration coefficients, and the role parameters make no
detectable contribution. For SHADE,
L-SHADE and L-SRTDE it is the population size. Why subset tuning chose smaller populations remains open. Possible reasons
are the larger dimensions of the subset tuning instances (up to $n=900$, compared with $D\le100$), the smaller number of
evaluations per variable and the problem class itself. On the two SJC818 instances, the run budget allows 497 and 299
evaluations per variable, and Piotrowski's finding that the best DE population size depends on the
budget~\cite{piotrowski2017} is consistent with the second reason without ruling out the others. On these instances, the
parameters that mattered were thus the population size of DE and the base parameters of PSO, which suggests where to
look first when a continuous configuration is reused on a decoded subset problem.

The two tuning protocols differ in more than the problem class (Table~\ref{tab:configs}), so the problem class
cannot be separated from the protocol. Each configuration comes from a single run of a stochastic tuner,
and the variability between independent tuning runs was not measured.

\section{Conclusion and future work}\label{sec:conclusion}

In this paper, we compared configurations of the 25 metaheuristics tuned on subset problems and on continuous
benchmarks. On ten maximum-coverage instances, the subset-tuned configuration was significantly better in 72
algorithm--instance pairs and worse in 21, and no difference was detected in 157. Differences appeared in 19 of the 25
algorithms. For the seven algorithms examined in detail, these differences are much larger than those between
configurations returned by the same tuning run. Swapping parameter groups showed that the inertia weight and
acceleration coefficients account for the gain of three role-based PSO hybrids, the population size that of three DE
algorithms at $n=818$, and the role probabilities the preference of one PSO hybrid for the continuous configuration.
Natural next steps are to swap individual parameters, repeat the tuning runs, extend the population swap to $n=3038$,
consider other subset problems and tune both problem classes under comparable protocols to separate the effect of the
problem class from that of the protocol.

\begin{credits}
\subsubsection{\ackname} The authors gratefully acknowledge Sano -- Centre for Computational Personalised Medicine --
International Research Foundation for providing computational resources on its internal computing cluster
and the Pozna\'n Supercomputing and Networking Center (PCSS)
for providing computational resources within grant no.~pl0590-01.

\subsubsection{Data Availability.} Both data and source code are publicly available.
{Data}: \url{https://doi.org/10.71580/SANO/QPU2E7}.
{Code}: \url{https://doi.org/10.5281/zenodo.24090959} and 
\url{https://github.com/purbancz/metaheuristic-parameter-transfer}.

\subsubsection{\discintname} The authors have no competing interests to declare that are relevant to the content of
this article.
\end{credits}

\FloatBarrier
\bibliographystyle{splncs04}
\bibliography{refs}
\end{document}

%% file: tables/tab_configs.tex
\begingroup\footnotesize
\setlength{\tabcolsep}{3pt}
\begin{tabular}{@{}>{\raggedright\arraybackslash}p{2.75cm}>{\raggedright\arraybackslash}p{5.35cm}>{\raggedright\arraybackslash}p{3.6cm}@{}}
\toprule
 & Subset-tuned (S) & Continuous-tuned (C) \\
\midrule
Tuning instances & 14: seven OR-Library graphs ($n=100$--$900$), each as a p-median and a p-centre problem & 36: nine benchmark functions in dimensions 20 and 100, two random instances each \\
Evaluations per algorithm run & \mbox{$\min(\max(20p(n-p),5\cdot10^3),2\cdot10^5)$} & \mbox{$\min(10^4D,2.5\cdot10^5)$} \\
Tuning budget (algorithm runs) & $1000\sqrt{k}$ & $1000\,k$ \\
Boundary handling in tuning & reflection & clipping \\
\bottomrule
\end{tabular}
\endgroup

%% file: tables/tab_instances.tex
\begingroup\footnotesize
\setlength{\tabcolsep}{2pt}
\begin{tabular}{@{}lccccccc@{}}
\toprule
Instance & $n$ & $p$ & Radius & Optimum & \shortstack{Coverage (\%)} & Evaluations & \shortstack{Solved by\\baselines} \\
\midrule
GR100 S50 p10 & 100 & 10 & 50 & 76 & 76.0 & 90{,}000 & yes \\
GR100 S65 p8 & 100 & 8 & 65 & 90 & 90.0 & 73{,}600 & no \\
GR150 S75 p10 & 150 & 10 & 75 & 109 & 72.7 & 140{,}000 & no \\
GR150 S80 p10 & 150 & 10 & 80 & 110 & 73.3 & 140{,}000 & no \\
SJC324 S800 p2 & 324 & 2 & 800 & 247 & 76.2 & 64{,}400 & yes \\
SJC324 S1200 p1 & 324 & 1 & 1{,}200 & 271 & 83.6 & 32{,}300 & yes \\
SJC818 S800 p5 & 818 & 5 & 800 & 582 & 71.1 & 406{,}500 & yes \\
SJC818 S1200 p3 & 818 & 3 & 1{,}200 & 603 & 73.7 & 244{,}500 & yes \\
PCB3038 S400 p17 & 3{,}038 & 17 & 400 & 2{,}468 & 81.2 & 1{,}000{,}000 & no \\
PCB3038 S400 p20 & 3{,}038 & 20 & 400 & 2{,}736 & 90.1 & 1{,}000{,}000 & no \\
\bottomrule
\end{tabular}
\endgroup

%% file: tables/tab_m1a.tex
\begingroup\footnotesize
\setlength{\tabcolsep}{3pt}
\begin{tabular}{@{}lccccc@{}}
\toprule
Algorithm & Favoured & Swapped group & Outcome & C$\leftarrow$S & S$\leftarrow$C \\
\midrule
AddPSO-R & C & role probabilities & carries & 4/4, 0.91 & 3/4, 1.00 \\
AddPSO-R-Var & S & PSO base ($w, c_1, c_2$) & carries & 4/4, 1.02 & 4/4, 1.00 \\
AddPSO-W & S & PSO base ($w, c_1, c_2$) & carries & 4/4, 0.97 & 4/4, 1.04 \\
DPSO-W & S & PSO base ($w, c_1, c_2$) & carries & 4/4, 1.06 & 4/4, 1.06 \\
PDPSO-R & C & role fractions & contributes & 0/4, 0.57 & 4/4, 1.06 \\
PDPSO-R-Var & S & PSO base ($w, c_1, c_2$) & contributes & 0/4, 0.32 & 2/4, 0.73 \\
PDPSO-R-Var & S & role fractions & contributes & 0/4, 0.46 & 4/4, 1.05 \\
IKUN-GA & S & variation operators & contributes & 2/4, 0.73 & 0/4, 0.23 \\
\bottomrule
\end{tabular}
\endgroup

%% file: tables/tab_m3.tex
\begingroup\scriptsize
\setlength{\tabcolsep}{3pt}
\begin{tabular}{@{}lcccccc@{}}
\toprule
Algorithm & \shortstack{Pop. factor\\S / C} & $N_0$ S / C & \shortstack{$A_{12}$\\(S800, S1200)} & Outcome & C$\leftarrow$S & S$\leftarrow$C \\
\midrule
SHADE & 0.21 / 1.27 & 170 / 1{,}037 & 1.00, 0.84 & carries & 2/2, 1.07 & 2/2, 0.96 \\
L-SHADE & 2.00 / 5.00 & 1{,}636 / 4{,}090 & 0.89, 0.80 & carries & 2/2, 1.11 & 2/2, 1.07 \\
L-SRTDE & 2.13 / 9.40 & 1{,}741 / 7{,}686 & 0.98, 0.94 & carries & 2/2, 0.91 & 2/2, 1.06 \\
jSO & 5.29 / 8.29 & 1{,}014 / 1{,}590 & 0.50, 0.50 & \shortstack{no effect} & 0/2 & 0/2 \\
\bottomrule
\end{tabular}
\endgroup